\documentclass[letterpaper]{article} 
\usepackage{aaai2027}  
\usepackage[hyphens]{url}  
\usepackage{graphicx} 
\usepackage{natbib}  
\usepackage{caption} 
\usepackage{amsmath,amssymb}
\usepackage{array,booktabs,makecell}

\title{When Does Text Help? Predictive Utility for Time-Series Forecasting}
\author{
    Joanie Hayoun Chung\textsuperscript{\rm 1,\rm 2},
    Seunghan Lee\textsuperscript{\rm 1},
    Jun Seo\textsuperscript{\rm 1},
    Minjae Kim\textsuperscript{\rm 1},
    Jaehoon Lee\textsuperscript{\rm 1},
    Junhyeok Kang\textsuperscript{\rm 1},
    Sangjun Han\textsuperscript{\rm 1},
    Tae Yoon Lim\textsuperscript{\rm 1},
    Dongwan Kang\textsuperscript{\rm 1},
    Hwanil Choi\textsuperscript{\rm 1},
    Sungdong Yoo\textsuperscript{\rm 1},
    Soonyoung Lee\textsuperscript{\rm 1},
    Wonbin Ahn\textsuperscript{\rm 1}
}
\affiliations{
    \textsuperscript{\rm 1}LG AI Research, Seoul, South Korea\\
    \textsuperscript{\rm 2}Department of Statistics, Korea University, Seoul, South Korea
}

\begin{document}
\maketitle

\begin{abstract}
Textual context can improve time-series forecasts when it carries information not already reflected in the numerical history, but it can also be redundant or noisy. Existing text-augmented forecasters focus on \emph{how} to use text, leaving open \emph{whether} a given context is worth using at all. We define predictive utility as the information context provides about the target beyond the observed series, and estimate it from historical reference populations without fitting a forecasting model. To this end, we propose Utility-Informed Text Forecasting (UTIF), which keeps the numerical forecast as its default and combines historical utility estimates with the current forecast state to decide how much of a text-derived correction to admit. On Time-MMD, UTIF achieves the lowest average normalized MSE (0.5812) and MAE (0.4235) among nine series-only and multimodal baselines. In a controlled ablation we show that always using text increases error by 2.44\%, while UTIF recovers 91.5\% of this degradation and outperforms adaptive gating without predictive utility. Across Time-MMD and FNSPID, predictive utility is strongest when text is matched to its correct target and drops sharply when that pairing is broken. Utility rankings under correct pairing are more consistent across splits, supporting predictive utility as a meaningful signal.
\end{abstract}

\section{Introduction}
Textual context has become an increasingly important source of information for time-series forecasting.
In domains such as finance, healthcare, and demand forecasting, text can reveal events, expectations, and qualitative changes that are difficult to infer from numerical histories alone.
Accordingly, recent work has developed sophisticated methods for representing text, aligning it with temporal observations, and integrating the two modalities, from reprogramming language models as forecasters \citep{timellm, gpt4mts} to cross-attention \citep{tgforecaster, modalityaware} and gated or constrained text pathways \citep{msgca, cfa}.
These advances primarily address how textual context should be incorporated once it is available.
However, they leave a more fundamental question largely implicit: does the available text contain predictive information about the target beyond the observed series, and when should that information influence the forecast?
A model may attend strongly to a text representation or assign it a large fusion weight, but neither quantity is designed to measure the predictive value that text contributes beyond the time-series input.

The answer can vary substantially across instances.
A context may carry information not yet reflected in the series, largely repeat information the series already contains, or provide little additional predictive signal, and recent work shows that the gains from multimodal forecasting depend strongly on the setting \citep{whenmm}.
In standard end-to-end fusion, attention weights and learned gates are optimized through the forecasting objective, but their values are not explicitly supervised to represent the incremental predictive value of text.
Recent work further reports text collapse, where a text branch can converge to a largely content-independent mapping despite being trained jointly with the numerical forecaster \citep{restts}.

The information available in the context and the gain realized by a particular forecaster are distinct. A model-based comparison reflects both the information in the text and the forecaster's ability to extract and use it \citep{xu2020theory, ethayarajh2022understanding}.
Moreover, such a quantity can only be observed after the target is realized, whereas the decision of whether to use text must be made at the forecast origin.

To address this problem, we propose Utility-Informed Text Forecasting (UTIF), which separates the measurement of predictive utility from its use at forecast time.
We define the predictive utility of textual context as its conditional mutual information with the target given the series, which corresponds to the reduction in optimal achievable log loss when the context is added.
This makes utility a property of the data distribution rather than of a particular trained forecaster. Because it cannot be defined from a single forecast window, we estimate it over historical reference populations. At prediction time, UTIF combines these estimates with forecast-specific routing features to control how much a text-derived correction changes the numerical forecast.
Because the correction is added directly to the numerical forecast, setting the admission weight to zero recovers that numerical forecast exactly.
Thus, whether and how strongly text enters the forecast is explicitly informed by an estimate of predictive utility measured on past outcomes, rather than being learned only through the forecasting objective.

Our contributions are as follows.
\begin{itemize}
    \item \textbf{Predictive utility.}
    We define the ideal incremental value of text as $I(Y;C\mid X)$ and construct a predictor-independent estimate over historical reference populations using fixed, low-dimensional series statistics.

    \item \textbf{Utility-informed forecasting.}
    UTIF combines historical predictive utility with forecast-time routing features to selectively scale a text-derived correction while retaining the numerical forecast as its default.

    \item \textbf{Empirical evidence.}
    UTIF achieves the lowest average normalized MSE and MAE on Time-MMD \citep{timemmd}. In a controlled matched ablation, UTIF recovers 91.5\% of the degradation from unconditional text augmentation and significantly improves over the otherwise matched adaptive gate without utility. On Time-MMD and FNSPID \citep{fnspid}, utility estimates are stronger under correct text--target correspondence and more consistent across data splits.
\end{itemize}

\section{Related Work}
\label{sec:related}

\paragraph{Text-augmented forecasting.}
Time-series forecasting has advanced through Transformer variants \citep{autoformer, patchtst, itransformer}, strong linear and MLP models \citep{Zeng2022AreTE, tide, wang2023timemixer}, and pretrained foundation models \citep{timesfm, moirai, chronos}, all of which operate on the numerical series alone.
A parallel line incorporates text by prompting or reprogramming language models \mbox{\citep{timellm, gpt4mts, timecma}}, by aligning text and series through attention \citep{tgforecaster, dualforecaster, text2freq, modalityaware}, or through gated fusion of financial news and prices \mbox{\citep{msgca}}, supported by multimodal benchmarks such as Time-MMD \mbox{\citep{timemmd}}. The closest recent methods treat the interface between the two modalities explicitly \mbox{\citep{tess, cfa}}.
These methods largely assume that text, once well represented and aligned, improves the forecast.
Yet the gains of multimodal forecasters depend strongly on the setting \citep{whenmm}, and text branches can collapse to mappings that ignore the content of the text \citep{restts}.
On Time-MMD, \citet{sridhar2026semanticstructure} find that replacing or shuffling text barely changes forecast error for the three architectures they audit, suggesting that apparent multimodal gains can arise even when a model makes little use of textual meaning.
UTIF instead measures the incremental predictive information in text before deciding whether to apply a correction.
 
\paragraph{Adaptive fusion.}
Many methods make fusion depend on the input, through gated or dynamic routing \citep{arevalo2017gated, dynmm} or through rebalancing that counters modality imbalance and negative transfer \citep{gradblend, ogmge, greedymm, mla}.
In forecasting, recent methods gate or constrain the text pathway to keep it from degrading the forecast \citep{cfa, tess, msgca}.
In these approaches, modality use is generally learned through the downstream task objective rather than supervised by an explicit measure of the modality's predictive value. 
\citet{zhou2026contextrouting} use conditional mutual information and the strength of a last-value shortcut as dataset-level diagnostics of when routing helps. UTIF instead estimates utility over historical populations whose outcomes precede the forecast origin and supplies that estimate as an explicit input to a forecast-time gate.

\paragraph{Measuring the value of a modality.}
A growing literature quantifies how much a model relies on each modality through Shapley values and related scores \citep{mmshap, perceptualscore, shape}, increasingly for individual samples \citep{samplevaluation, lsmi}, or through partial information decomposition \citep{pid}, and theory characterizes when multimodality helps at all \citep{huangprovably}.
Many of these measures depend on a trained model, as do measures of predictor-relative usable information and their pointwise counterparts~\citep{xu2020theory,ethayarajh2022understanding}. 
They therefore inherit that model's capacity and training, and they serve diagnosis or training-time rebalancing rather than forecast-time decisions. 
Even sample-level valuation, which attributes a trained model's output on each sample to its modalities, measures how much that model relies on text rather than how much the text is worth. 
UTIF measures the incremental information available in historical context independently of how a trained model uses it.

Closest to our question, \citet{zheng2026overcoming} keep a context in a forecasting benchmark only if a strong forecaster scores better with it than without it, a per-window criterion defined through one model and used to filter data rather than to guide a forecast.
Model-free information-theoretic quantities such as transfer entropy \citep{schreiber2000measuring} and conditional mutual information in feature selection \citep{brown2012conditional} are close to our definition. 
They are typically used as population-level measures of dependence or relevance rather than as forecast-time control signals. 
UTIF instead uses such a population-level estimate as a forecast-time control signal.

\section{Predictive Utility of Textual Context}
\label{sec:utility}
 
\subsection{Setup}
\label{sec:setup}
We consider forecasting instances that pair an observed numerical history with textual context available at the forecast origin.
A forecasting instance $q$ consists of a series and a forecast origin.
It carries a window $X_q \in \mathbb{R}^{L\times M}$ of $L$ past steps and $M$ channels, a set of context units
$C_q = \{c_{q,1},\dots,c_{q,K_q}\}$ available no later than the forecast origin, and a future target $Y_q$.
The number of context units $K_q$ may be zero; we retain such instances because whether context is available at all is part of the setting we study.
The forecasting task is to learn $\hat Y_q = F_\theta(X_q,C_q)$.

\subsection{Predictive Utility}
\begin{figure*}[t]
    \centering
    \includegraphics[width=\textwidth]{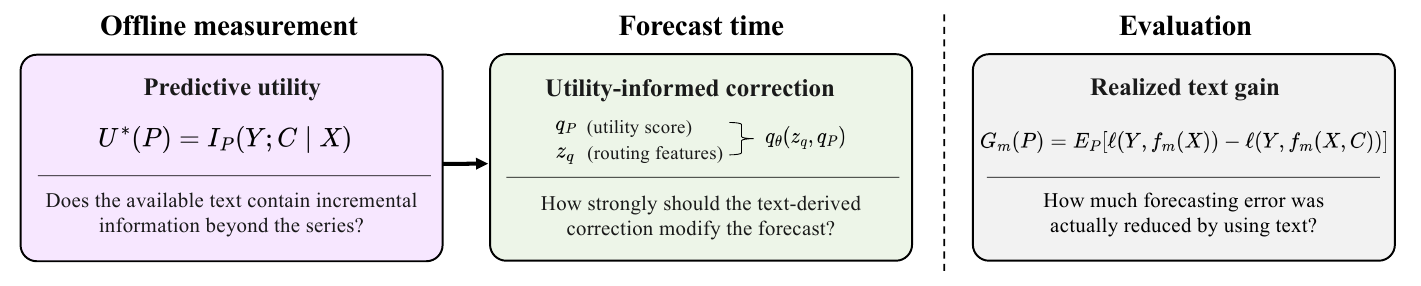}
    \caption{
    Conceptual separation of predictive utility, forecast-time correction, and realized text gain.
    Predictive utility is defined offline over a historical reference population $P$ and measures incremental information in text beyond the observed series.
    At forecast time, UTIF combines the corresponding utility score $q_P$ with routing features $z_q$ to control the text-derived correction.
    Realized gain $G_m(P)$ is observed only after the target becomes available and depends on the forecasting model and training procedure.
    }
    \label{fig:utility-concept}
\end{figure*}

\label{sec:def}
A natural way to ask whether context is worth using is to compare a forecaster's loss with and without the context.
The loss reduction realized by a particular forecaster, however, depends both on the predictive information available in the context and on that forecaster's ability to extract and use it.
It can therefore vary with the model class and training procedure even when the underlying data are unchanged
\citep{xu2020theory, ethayarajh2022understanding}.
Such a quantity is useful for characterizing how a particular model uses text, but defining text utility by it would make the target itself depend on the model that produced it.

We instead ask how much the \emph{optimal achievable expected log loss} can decrease when context is made available.
Let
\[
R(Z)=\inf_f \mathbb{E}[-\log f(Y\mid Z)]
\]
denote the smallest expected log loss attainable by a predictor observing inputs $Z$.
Comparing the optimal risks with and without context gives
\begin{equation}
\begin{aligned}
R(\varnothing)-R(C) &= I(Y;C),\\
R(X)-R(X,C) &= I(Y;C\mid X).
\end{aligned}
\label{eq:ceiling}
\end{equation}
Under log loss, these differences are exactly the mutual and conditional mutual information.
Both are non-negative: a predictor given additional context can always ignore it, so providing $C$ cannot worsen the optimal achievable risk.

\paragraph{Definition.}
We call the conditional quantity the predictive utility of textual context.
Since mutual information is a functional of a joint distribution rather than of a single realization, utility is defined relative to a reference population $P$ of comparable forecasting instances:
\begin{equation}
\begin{aligned}
U_{\mathrm{standalone}}(P) &= I_{P}(Y;C), \\
U^*(P) &= I_{P}(Y;C\mid X).
\end{aligned}
\label{eq:utilities}
\end{equation}

Figure~\ref{fig:utility-concept} separates predictive utility from two related quantities: the forecast-time decision of how strongly to apply a text-derived correction, and the realized text gain observed only after the target becomes available.
A single forecasting instance cannot establish the joint distribution needed to estimate utility. We instead group comparable historical instances and use their joint variation in series, context, and outcomes. A broad population supplies more observations but can wash out relationships that hold only in particular settings. A narrow population is more specific, at the cost of higher estimation variance. The choice of $P$ balances contextual specificity with statistical estimability and determines the granularity of the utility estimate.

We focus on the incremental utility $U^*$, because the question of interest is whether text provides predictive information \emph{beyond} what is already contained in the series.
The standalone quantity $U_{\mathrm{standalone}}$ characterizes the predictive information in context without conditioning on the series.

Equation~\eqref{eq:ceiling} is exact under log loss, whereas our forecasting experiments are evaluated by squared error.
For a scalar target under joint Gaussianity,
\[
\mathrm{Var}(Y\mid X,C)
=
\mathrm{Var}(Y\mid X)\,
e^{-2 I(Y;C\mid X)},
\]
so larger incremental utility corresponds to a larger achievable reduction in conditional error variance.
We therefore use conditional mutual information as a model-independent measure of incremental predictive content, rather than as a direct surrogate for the MSE improvement of a particular forecaster. The forecasting experiments separately evaluate whether incorporating this signal improves squared-error forecasting.

\subsection{Measuring Utility}
\label{sec:targets}
The population quantity in Equation~\eqref{eq:utilities} is not directly observed and must be estimated from historical data.
A Gaussian-copula estimator measures conditional dependence from rank-transformed observations without fitting a forecaster \citep{ince2017statistical}. The rank transform reduces sensitivity to differences in marginal scale. Conditioning on fixed, low-dimensional series statistics makes dependence estimation feasible within a historical population, whose sample size may be modest relative to the dimension of the full lookback window.

Let $\hat I_{\mathrm{cop}}$ denote this estimator, $Z_X$ the fixed statistical representation of the observed series, and $\bar C$ the reduced representation of the context. 
To correct the positive bias of finite-sample dependence estimates, we subtract a population-specific null mean.
For a historical reference population $P$, we estimate
\begin{equation}
\begin{aligned}
u_P ={}& \hat I_{\mathrm{cop},P}(Y;\bar C\mid Z_X)\\
       &-\mathbb E_{\pi}\!\left[
       \hat I_{\mathrm{cop},P}(Y;\bar C_\pi\mid Z_X)
       \right].
\end{aligned}
\label{eq:cop-targets}
\end{equation}
The operational measurement differs from the ideal quantity in two respects. First, it conditions on the fixed low-dimensional series representation $Z_X$ rather than the full history $X$. Second, it represents the available text through the reduced context representation $\bar C$. Thus, $u_P$ should be interpreted as a null-centered estimate of incremental dependence at the granularity retained by these representations, rather than as an exact estimator of $U^*(P)$. The fixed representations are deliberately independent of the downstream forecaster so that the resulting measurement does not change with the forecasting architecture.

\paragraph{Null centering.}
Finite-sample dependence estimates can be positive even when the pairing between context and target carries no real signal.
Neighboring forecasting windows can overlap, so an unrestricted independent permutation can disrupt the temporal structure present in the observed data. 
We instead pair each target with context drawn from an earlier forecast origin of the same domain, which breaks the specific text--target correspondence while respecting chronology and causal availability (Appendix~\ref{app:implementation}). 
If the signal depends on the actual text--target relationship, its strength should fall when that correspondence is broken. The pairing controls in Section~\ref{sec:analysis} test this implication.
A value near zero indicates dependence close to the level expected from the estimator under the null.
A negative estimate places the observed statistic below the null mean. Population mutual information remains non-negative.

\paragraph{Reference populations and timing.}
A valid reference population must satisfy two requirements.
First, it should contain comparable historical instances over which a population-level dependence quantity can be estimated.
Second, every outcome used to construct a measurement must be observed before the forecast origins that use it.
On Time-MMD, populations are formed from historical windows within a domain and chronological block. Test forecasts use measurements constructed from pre-test windows. Section~\ref{sec:analysis} examines heterogeneity, null calibration, and reproducibility across these populations.

\section{Utility-Informed Text Forecasting}
\label{sec:method}

\begin{figure*}[t]
\centering
\includegraphics[width=\textwidth]{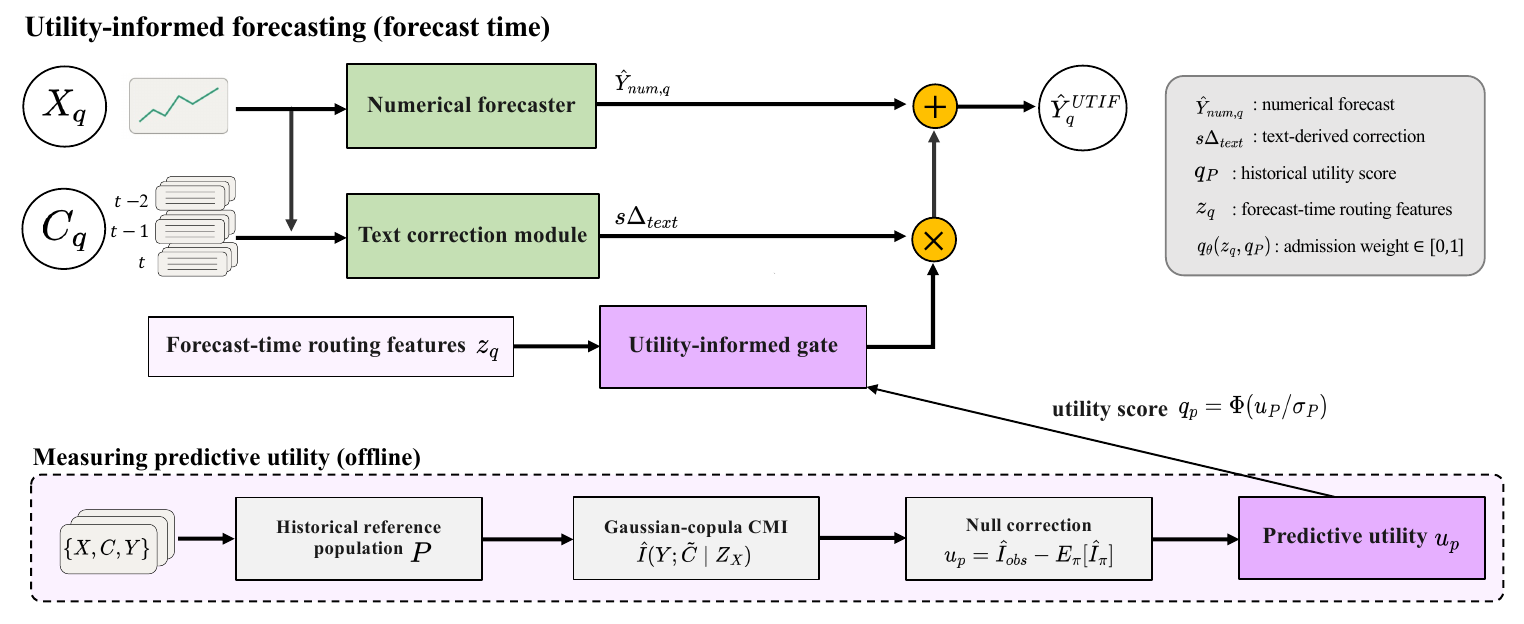}
\caption{Overview of UTIF. Predictive utility is estimated offline from historical reference populations using null-corrected conditional mutual information and mapped to a bounded historical score $q_P$. At forecast time, the gate combines $q_P$ with routing features $z_q$ to scale a text-derived correction to the numerical forecast. Setting the admission weight to zero recovers the numerical forecast exactly.}
\label{fig:framework}
\end{figure*}

UTIF uses the historical utility estimates from Section~\ref{sec:utility} to control how strongly textual context modifies the forecast.
Figure~\ref{fig:framework} illustrates this two-stage construction.

Text can help, repeat what the series already reveals, or introduce noise. UTIF therefore keeps the numerical forecast as its default and uses text only to propose a correction. Operating in prediction space separates proposing a change from deciding how much of it to apply, while allowing the numerical forecaster and correction module to use different internal architectures. The gate combines the historical utility score $q_P$ with forecast-time routing features $z_q$. The two inputs are complementary: $q_P$ summarizes historical context--target dependence, whereas $z_q$ characterizes the proposed correction and the current forecasting state.
Accordingly, $q_P$ is not used as a standalone predictor of realized text gain; instead, it provides historical evidence that is interpreted jointly with forecast-time routing features.

\paragraph{Numerical forecaster.}
The numerical forecaster produces $\hat Y_{\mathrm{num},q}=f_X(X_q)$ from the observed series.

\paragraph{Text correction module.}
At forecast origin $q$, the module proposes a correction $\Delta_{\mathrm{text},q}$ using $X_q$ and $C_q$. We form this correction by subtracting a corresponding series-only forecast from a text-augmented forecast.
This construction isolates the change proposed by the text pathway, so the gate can suppress that change without altering the numerical forecast itself.

\paragraph{Utility score and routing features.}
For the applicable historical reference population \(P\), we map \(u_P\) to a bounded utility score \(q_P=\Phi(u_P/\sigma_P)\), where \(\Phi\) is the standard normal cumulative distribution function and \(\sigma_P\) is the horizon-averaged null standard deviation. Scaling by the null variability places utility estimates from different reference populations on a comparable evidence scale, while the transformation maps null-level evidence near \(q_P=0.5\). When a reliable population-level estimate is unavailable, we use this neutral score rather than imposing directional evidence. The forecast-time routing features \(z_q\) summarize the current forecasts, proposed correction, forecast setup, and context metadata.
All forecasts assigned to the same historical reference population share the same $q_P$ and forecast-specific variation enters through $z_q$.

\paragraph{Utility-informed gate.}
The gate produces an admission weight $g_q=g_\theta(z_q,q_P)\in[0,1]$. Its output controls how much of the text-derived correction is added to the numerical forecast:
\begin{equation}
\hat Y_{\mathrm{UTIF},q}
=
\hat Y_{\mathrm{num},q}
+
g_q\,s\,\Delta_{\mathrm{text},q},
\label{eq:fusion}
\end{equation}
where $s$ is a scalar correction scale.

\paragraph{Gate training.} We train the admission rule while keeping the numerical forecast and text-derived correction fixed.
The objective balances forecasting accuracy against a preference for sparse text intervention:
\begin{equation}
\begin{aligned}
\mathcal{L}_{\mathrm{gate}}
={}& \frac{1}{|\mathcal R|}
\sum_{r\in\mathcal R}
\Bigg[
\frac{1}{5}\sum_{i=1}^{5} \\
&\qquad \frac{\mathrm{MSE}_{r}\!\left(\hat Y^{\mathrm{num}}_i+g_i s\Delta^{\mathrm{text}}_i,\,Y\right)}{\sigma_r^2} \\
&\qquad +\lambda_{\mathrm{sp}}\,
\frac{1}{5n_r}
\sum_{i=1}^{5}\sum_{q\in r}g_{i,q}
\Bigg].
\end{aligned}
\label{eq:gate-objective}
\end{equation}

Here $\mathcal R$ denotes chronological slice--domain groups, $i$ indexes the five forecasting seeds, $n_r$ is the number of forecast origins in group $r$, and $\sigma_r^2$ is the target variance within group $r$.
The first term is the equal-group variance-normalized forecasting loss, while the sparsity term discourages unnecessary departures from the numerical forecast.

Hyperparameter selection follows a forward-chaining protocol in which each validation slice is evaluated using a gate fitted, within each domain, on preceding chronological slices.
Further optimization details are given in Appendix~\ref{app:implementation}.

\begin{table*}[t]
\centering
\footnotesize
\setlength{\tabcolsep}{3pt}
\begin{tabular}{lrrrrrrrrr}
\toprule
Method & Agriculture & Climate & Energy & \makecell{Public\\Health} & Security & SocialGood & Traffic & \makecell{Avg. norm.\\MSE $\downarrow$} & \makecell{Avg. norm.\\MAE $\downarrow$} \\
\midrule
\multicolumn{10}{l}{\textit{Series-only}} \\
DLinear & \textbf{0.0882} & 1.1203 & \underline{0.1667} & 0.5727 & \underline{1.1666} & 0.4513 & 0.9587 & 0.6464 & 0.4701 \\
PatchTST & 0.0899 & 1.1095 & 0.1986 & 0.5348 & 1.1961 & 0.4675 & 0.6724 & 0.6098 & 0.4453 \\
iTransformer & \underline{0.0883} & 1.0347 & 0.2134 & 0.6761 & 1.2103 & 0.4898 & 0.6743 & 0.6267 & 0.4460 \\
Transformer & 0.0929 & \textbf{0.9601} & 0.1723 & 0.6814 & 1.2357 & 0.4846 & 0.6777 & 0.6150 & \underline{0.4429} \\
TimeMixer & 0.0916 & 1.1105 & 0.2264 & 0.5953 & \textbf{1.1238} & 0.5184 & 0.7103 & 0.6252 & 0.4514 \\
LSTM & 0.0927 & \underline{0.9664} & \textbf{0.1461} & 0.7156 & 1.2818 & \underline{0.4452} & 0.8558 & 0.6434 & 0.4494 \\
\midrule
\multicolumn{10}{l}{\textit{Multimodal}} \\
MM-TSFlib & 0.1881 & 1.0759 & 0.2153 & \underline{0.5340} & 1.1847 & 0.4685 & \underline{0.6510} & 0.6168 & 0.4647 \\
CFA & 0.0911 & 1.1110 & 0.1910 & \textbf{0.5297} & 1.1932 & 0.4555 & 0.6658 & \underline{0.6053} & 0.4432 \\
REST-TS & 0.0905 & 1.0352 & 0.2186 & 0.6842 & 1.2007 & 0.4898 & 0.6847 & 0.6291 & 0.4474 \\
\midrule
\multicolumn{10}{l}{\textit{Ours}} \\
UTIF & \textbf{0.0882} & \textbf{0.9601} & 0.1734 & 0.5989 & 1.1937 & \textbf{0.4310} & \textbf{0.6231} & \textbf{0.5812} & \textbf{0.4235} \\
\bottomrule
\end{tabular}
\normalsize
\caption{Time-MMD forecasting results. We report normalized MSE by domain and equal-weight averages over seven domains on the canonical 20\% test split. Predictions are averaged across five seeds. CFA and MM-TSFlib use PatchTST. Bold and underlining denote the best and second-best results.}
\label{tab:timemmd-main}
\end{table*}

\section{Experiments}
\label{sec:experiments}

Our experiments address three complementary questions. 
We first compare end-to-end forecasting performance, then isolate the contribution of utility-informed admission under fixed numerical and text forecasters, and finally test whether the utility measurement itself exhibits pairing specificity and temporal reproducibility.

\subsection{Experimental Setup}
\label{sec:expsetup}

\paragraph{Benchmark and protocol.}
Time-MMD \citep{timemmd} contains nine domains. We evaluate Agriculture, Climate, Energy, Public Health, Security, SocialGood, and Traffic using the benchmark's chronological 70/10/20 split within each domain and a common monthly/weekly short-horizon protocol. The lookback and forecast horizon are 8 and 6 steps for monthly domains and 36 and 12 steps for weekly domains. We exclude Economy, whose released series requires temporal reordering before positional splitting, and Environment, which has daily observations and a distinct forecasting regime. 
All model selection is restricted to the chronological training and validation portions.

\paragraph{Baselines.} We compare against six series-only forecasters (DLinear \citep{Zeng2022AreTE}, PatchTST \citep{patchtst}, iTransformer \citep{itransformer}, Transformer \citep{NIPS2017_3f5ee243}, TimeMixer \citep{wang2023timemixer}, and LSTM \citep{hochreiter1997long}) and multimodal forecasters (MM-TSFlib \citep{timemmd}, CFA \citep{cfa}, and REST-TS \citep{restts}). For CFA and MM-TSFlib, Table~\ref{tab:timemmd-main} reports the common PatchTST configuration. Appendix~\ref{app:timemmd} provides the additional backbone comparisons. 

\paragraph{Textual context.}
On Time-MMD, $C_q$ contains timestamped factual summaries drawn from domain-specific reports and other public sources, such as energy reports and public-health updates \citep{timemmd}. We align these facts to the numerical forecast origin using their timestamps. Both the utility estimator and the forecasting model restrict the text for an instance to facts available by that origin. Appendix~\ref{app:implementation} describes the selection and encoding of the eligible facts.

\paragraph{UTIF instantiation.}
The benchmark numerical path uses a validation-selected convex combination of series-only forecasters. 
The text-derived correction is the text-augmented PatchTST forecast minus its series-only counterpart. 
Controlled ablation uses that series-only PatchTST forecast as its numerical path and holds both components fixed across variants (Appendix~\ref{app:implementation}).
Utility estimation is performed offline, and the admission gate adds approximately 3\,$\mu$s per forecast window on a single CPU thread (Appendix~\ref{app:implementation}).

\paragraph{Metrics and uncertainty.}
Avg. normalized MSE is the equal-weight mean across the seven domains of $\mathrm{MSE}_d/\operatorname{Var}(Y_d)$, with variance computed on each domain's test targets. 
Avg.\ normalized MAE analogously averages $\mathrm{MAE}_d/\operatorname{sd}(Y_d)$. 
Both metrics are evaluated after averaging predictions across five forecasting seeds. 
Paired 95\% intervals use 2,000 moving-block bootstrap draws within domains, with block length equal to the forecast horizon in forecast origins. 
Differences are averaged with equal weight across domains.

\subsection{Main Forecasting Results}
\label{sec:results}
\label{sec:timemmd}

\begin{table*}[t]
\centering
\footnotesize
\setlength{\tabcolsep}{3pt}
\begin{tabular}{lrrrl}
\toprule
Method & Avg. normalized MSE & Rel.\ $\Delta$ vs.\ series-only & Recovery & UTIF$-$method [95\% CI] \\
\midrule
Series-only reference & \textbf{0.6067} & +0.00\% & 100.0\% & $+0.0013$ [$-0.0052$, $+0.0068$] \\
Always-Text & 0.6215 & +2.44\% & 0.0\% & $-0.0136$ [$-0.0249$, $+0.0001$]\\
Adaptive gate without utility & 0.6144 & +1.28\% & 47.5\% & $-0.0065$ [$-0.0134$, $-0.0005$]$^{*}$ \\
Shuffled-utility control & 0.6112 & +0.76\% & 69.0\% & $-0.0033$ [$-0.0085$, $+0.0013$] \\
UTIF & \underline{0.6079} & +0.21\% & 91.5\% & -- \\
\bottomrule
\end{tabular}
\normalsize
\caption{Controlled matched ablation on Time-MMD. The series-only and text-augmented PatchTST forecasters are fixed across rows; only the admission rule changes. Recovery is the fraction of Always-Text degradation removed relative to the series-only reference. Negative paired differences favor UTIF; $^*$ denotes a paired 95\% CI excluding zero.}
\label{tab:matched-ablation}
\end{table*}

UTIF achieves the lowest average normalized MSE (0.5812) and MAE (0.4235) in the Time-MMD comparison (Table~\ref{tab:timemmd-main}). Relative to CFA, the strongest multimodal baseline, UTIF reduces normalized MSE by 3.99\%. The reductions relative to REST-TS and iTransformer are 7.62\% and 7.26\%, respectively, and their paired 95\% intervals exclude zero (Appendix~\mbox{\ref{app:paired}}).
The numerical path alone obtains an average normalized MSE of 0.5822, compared with 0.5812 for full UTIF, indicating a modest additional contribution from the gated text correction.

UTIF's advantage varies across domains. It leads or ties on normalized MSE in four domains, while other methods lead on Energy, Public Health, and Security. UTIF nonetheless ranks no lower than sixth of ten methods in any domain and stays within 19\% of the best method in every domain, the smallest worst-case gap in Table~\ref{tab:timemmd-main}. As UTIF's numerical path combines the series-only forecasters, the benchmark does not isolate the effect of admitting text. The controlled matched ablation below tests that decision directly. Together, the results support keeping the numerical forecast as the default and admitting text as an optional correction.

\subsection{Ablation Studies}
\label{sec:matched-ablation}
The controlled matched ablation asks two questions. 
Does unconditional text augmentation introduce negative transfer? 
Does explicit predictive utility improve adaptive admission beyond routing learned from forecast loss alone? 
We hold both forecasters fixed and vary only the admission rule.

Always-Text applies the correction unconditionally, and the series-only reference withholds it. 
The matched adaptive gate without utility uses the routing features alone. 
The shuffled-utility control reassigns utility values across reference populations without fixed points and otherwise uses the same gate training and selection procedure as UTIF.
The matched series-only PatchTST is a separate training run from the standalone PatchTST baseline in Table~\ref{tab:timemmd-main}, while sharing the same architecture, learning rate, seeds, and data splits.

\begin{figure}[t]
  \centering \includegraphics[width=\columnwidth]{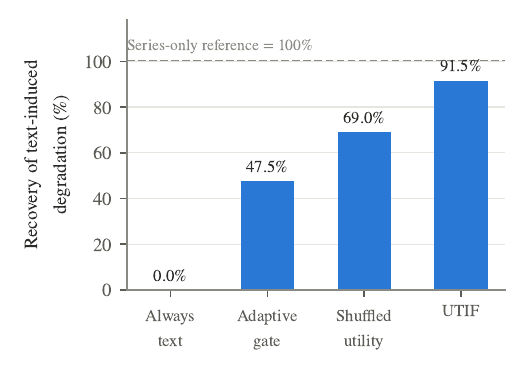}
  \caption{Recovery from text-induced degradation in the matched PatchTST ablation. Always-Text defines 0\% recovery and the series-only reference defines 100\%. UTIF recovers 91.5\% of the degradation.}
  \label{fig:text-degradation-recovery}
\end{figure}

Recovery is $(L_{\text{text}}-L)/(L_{\text{text}}-L_{\text{series}})$, with $L_{\text{text}}$ and $L_{\text{series}}$ denoting the Always-Text and series-only errors. 
In Table~\ref{tab:matched-ablation}, Always-Text increases average normalized MSE by 2.44\% relative to the series-only reference. 
Adaptive gating without utility recovers 47.5\% of this degradation, the shuffled-utility control recovers 69.0\%, and UTIF recovers 91.5\%, bringing performance close to the series-only reference (Figure~\ref{fig:text-degradation-recovery}). 
UTIF significantly improves on the adaptive gate without utility, reducing error by 1.06\% (paired difference $-0.0065$, 95\% CI $[-0.0134,-0.0005]$). 
UTIF thus approaches, but does not surpass, the series-only PatchTST reference. Per domain (Table~\ref{tab:matched-by-domain}), it performs on par with or better than the series-only reference in six of seven domains, and where always adding text hurts most (Climate), the gate stays closed and avoids the loss.

\subsection{Predictive Utility Analysis}
\label{sec:analysis}

We next ask whether predictive utility exhibits empirical structure independently of forecasting performance. We test two properties: pairing specificity and reproducibility across disjoint temporal partitions.

\begin{figure}[t]
  \centering
  \includegraphics[width=\columnwidth]{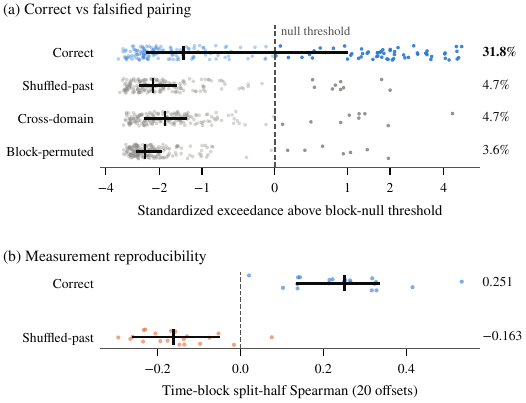}
  \caption{Predictive-utility validation on Time-MMD. (a) Correct pairing yields more above-null utility than three falsification controls. Points show standardized exceedance over the block-null threshold (zero on signed-log axis), percentages are rejection rates over 192 population--horizon units. (b) Utility rankings are reproducible across time-block splits only under correct pairing. Dots show 20 block offsets, ticks median, and bars the 10th--90th percentiles over 210 units.}
  \label{fig:utility-validation}
\end{figure}

\paragraph{Pairing specificity.}
Correctly paired context yields substantially more above-null utility than shuffled-past, cross-domain, or block-permuted context (Figure~\ref{fig:utility-validation}(a)).
A leave-one-null-out check yields a 7.2\% false-positive rate at the one-sided 2.5\% level (Appendix~\ref{app:frozen-utility-diagnostics}).
Utility also varies across the 37 historical populations, with a median of 0.007 and interquartile range $[-0.002,0.018]$.
Standalone utility shows nearly identical rejection rates for correct and shuffled-past context (0.672 vs.\ 0.661), whereas incremental utility clearly separates them (Table~\ref{tab:utility-validity}). On synthetic data with known conditional information, estimated utility closely tracks the injected signal strength (median Spearman 0.96), and under zero injection, conditioning on the series reduces the rejection rate from 54\% to 5.8\% (Appendix~\ref{app:frozen-utility-diagnostics}).

\paragraph{Reproducibility.}
Across 20 disjoint time-block splits, utility rankings are positively reproducible under the correct pairing (median Spearman $\rho=0.251$).
Under shuffled-past context, the median correlation falls to $-0.163$, and the ordering is no longer preserved (Figure~\ref{fig:utility-validation}(b)).

\paragraph{Robustness.} Conditioning on the compact representation $Z_X$ rather than the full series raises the possibility that text captures series information omitted by $Z_X$. Replacing the statistical conditioner with a pretrained time-series representation yields nearly the same utility ordering (Spearman $0.98$). Bootstrap rank stability is $0.667$ $[0.474,0.803]$ for correct context versus $0.436$ for shuffled-past context, and utility is only weakly associated with population size (Spearman $0.24$).
\paragraph{Cross-dataset validation.} To test whether these measurement properties are specific to Time-MMD, we repeat the utility-validation analysis in the independent financial-news setting FNSPID.
On FNSPID \citep{fnspid}, monthly utility is positive in 47 of 48 months under correct pairing (43 significant at $p\leq 0.05$, versus none for a wrong-entity placebo) and reproducible across disjoint entity halves (split-half Spearman 0.672 vs.\ 0.016; Appendix~\ref{app:fnspid}).

Taken together, the diagnostics show that measured utility depends on the correct pairing and that its relative ordering persists across historical partitions. The weak association with population size and close agreement across the two series representations support using the measurement as historical routing evidence. These diagnostics assess the measurement itself. Section~\ref{sec:matched-ablation} separately tests whether supplying it to the gate improves admission decisions.

\section{Conclusion}
We asked when textual context should modify a time-series forecast. Predictive utility measures the incremental information that context provides beyond the series, and UTIF combines its historical estimates with forecast-time routing features to scale a text-derived correction. UTIF achieves the lowest average normalized MSE and MAE on Time-MMD, and in the matched ablation, utility-informed gating recovers 91.5\% of the degradation from unconditional text augmentation and improves over adaptive gating without utility. Diagnostics on Time-MMD and FNSPID further support the pairing specificity and reproducibility of predictive utility. These results separate two questions that are often conflated in multimodal forecasting: whether context contains incremental predictive information and whether a forecasting system should act on it.

\paragraph{Limitations.} Utility is estimated at the population level from compact series and text summaries, so it approximates rather than equals $I(Y;C\mid X)$. The forecasting evaluation is limited to seven Time-MMD domains with short horizons.

\clearpage

\bibliography{ai4ts2027}

\clearpage

\appendix
\counterwithin{table}{section}

\section{Additional Time-MMD Baseline Results}
\label{app:timemmd}
Table~\ref{tab:additional-backbones} complements the benchmark in Table~\ref{tab:timemmd-main} with additional backbone configurations for CFA and MM-TSFlib.

\begin{table*}[t]
\centering
\footnotesize
\begin{tabular}{lrrrrrrrrr}
\toprule
Method & Agri. & Clim. & Energy & Health & Sec. & Social & Traffic & \makecell{Avg. norm.\\MSE $\downarrow$} & \makecell{Avg. norm.\\MAE $\downarrow$} \\
\midrule
CFA (iTransformer) & 0.0883 & 1.0311 & 0.2053 & 0.6902 & 1.2125 & 0.4898 & 0.7065 & 0.6320 & 0.4515 \\
MM-TSFlib (DLinear) & 0.1774 & 1.0837 & 0.1803 & 0.5628 & 1.1710 & 0.4513 & 0.9102 & 0.6481 & 0.4864 \\
MM-TSFlib (iTransformer) & 0.1772 & 1.0253 & 0.2176 & 0.5934 & 1.2414 & 0.5824 & 0.7186 & 0.6509 & 0.4700 \\
\bottomrule
\end{tabular}
\normalsize
\caption{Additional Time-MMD backbone configurations under the protocol of Table~\ref{tab:timemmd-main}.}
\label{tab:additional-backbones}
\end{table*}

\section{Paired Benchmark Statistics}
\label{app:paired}
Table~\ref{tab:paired-benchmark} gives the paired Time-MMD benchmark comparisons. All intervals use the moving-block procedure in Section~\ref{sec:expsetup}. Table~\ref{tab:matched-ablation} gives paired comparisons against UTIF for all matched variants. For Always-Text versus the series-only reference, the absolute difference is $+0.0148$ (paired 95\% CI $[-0.0027,+0.0283]$).

\begin{table*}[t]
\centering
\footnotesize
\begin{tabular}{lrrr}
\toprule
Comparator & Difference in Avg. normalized MSE & Relative difference & Paired 95\% CI \\
\midrule
CFA (PatchTST) & $-0.0241$ & $-3.99$\% & $[-0.0524,+0.0041]$ \\
REST-TS & $-0.0479$ & $-7.62$\% & $[-0.0752,-0.0259]$ \\
PatchTST & $-0.0286$ & $-4.70$\% & $[-0.0593,+0.0016]$ \\
MM-TSFlib (PatchTST) & $-0.0356$ & $-5.77$\% & $[-0.0757,+0.0021]$ \\
Transformer & $-0.0338$ & $-5.49$\% & $[-0.0761,+0.0080]$ \\
iTransformer & $-0.0455$ & $-7.26$\% & $[-0.0705,-0.0238]$ \\
\bottomrule
\end{tabular}
\normalsize
\caption{Paired Time-MMD comparison of UTIF against main-table baselines with paired statistics. Negative differences favor UTIF.}
\label{tab:paired-benchmark}
\end{table*}

\paragraph{Matched ablation by domain.}
Table~\ref{tab:matched-by-domain} breaks the matched ablation down by domain. The utility score and the admission weight are measured on the development slices, while the differences are test errors. In Climate, where historical utility is lowest, the gate stays closed and the Always-Text degradation ($+0.0895$) is removed. In Energy, selective admission turns a slightly harmful correction ($+0.0005$) into a gain ($-0.0031$), and in Traffic UTIF retains most of the text gain ($-0.0216$ of $-0.0290$). In Public Health, utility is high but always using text degrades test error; UTIF reduces this degradation by 47.5\% ($+0.0673$ to $+0.0353$). In Security, the low utility score keeps the gate nearly closed, which forgoes the text gain ($-0.0214$). In Table~\ref{tab:timemmd-main}, UTIF stays within 0.003 of its numerical path in Energy, Public Health and Security, so the remaining gap to the best method there mainly reflects the numerical ensemble.
Removing the forecast-time variation of the gate within each population changes development error by $-0.0005$ (95\% CI $[-0.0024, +0.0019]$), suggesting population-level component accounts for much of the observed effect.

\begin{table}[t]
\centering
\footnotesize
\setlength{\tabcolsep}{3pt}
\begin{tabular}{lrrrr}
\toprule
Domain & \makecell{mean\\$q_P$} & \makecell{mean\\$g$} & \makecell{Always-Text\\$-$ series} & \makecell{UTIF\\$-$ series} \\
\midrule
Agriculture   & 1.00 & 0.21 & $-0.0033$ & $-0.0019$ \\
Climate       & 0.27 & 0.00 & $+0.0895$ & $+0.0000$ \\
Energy        & 0.87 & 0.34 & $+0.0005$ & $-0.0031$ \\
Public Health & 0.95 & 0.51 & $+0.0673$ & $+0.0353$ \\
Security      & 0.38 & 0.05 & $-0.0214$ & $-0.0000$ \\
SocialGood    & --   & 0.00 & $0.0000$  & $0.0000$  \\
Traffic       & 0.87 & 0.39 & $-0.0290$ & $-0.0216$ \\
\midrule
Average       &      &      & $+0.0148$ & $+0.0013$ \\
\bottomrule
\end{tabular}
\normalsize
\caption{Matched ablation by domain. Mean utility score $q_P$ and mean admission weight $g$ are measured on the chronological development slices; differences are test normalized MSE relative to the matched series-only reference (negative favors the method). SocialGood has no textual context.}
\label{tab:matched-by-domain}
\end{table}

\paragraph{Admission variants on the numerical ensemble.}
Table~\ref{tab:ensemble-controls} applies the admission variants of the matched ablation to the numerical ensemble of Table~\ref{tab:timemmd-main}, with the same component forecasts, search budget and development-only selection. Under the strong numerical ensemble, the admission variants achieve similar forecasting performance, with paired confidence intervals covering zero.

\begin{table}[t]
\centering
\footnotesize
\setlength{\tabcolsep}{3pt}
\begin{tabular}{lrl}
\toprule
Configuration & \makecell{Avg. norm.\\MSE} & UTIF$-$config. [95\% CI] \\
\midrule
Numerical ensemble & 0.5822 & $-0.0010$ [$-0.0039$, $+0.0011$] \\
Adaptive gate without utility & 0.5808 & $+0.0003$ [$-0.0012$, $+0.0018$] \\
Shuffled-utility control & 0.5841 & $-0.0029$ [$-0.0056$, $+0.0006$] \\
UTIF & 0.5812 & -- \\
\bottomrule
\end{tabular}
\normalsize
\caption{Admission variants on the numerical ensemble (Time-MMD test). Paired moving-block bootstrap intervals as in Table~\ref{tab:paired-benchmark}.}
\label{tab:ensemble-controls}
\end{table}

\section{Predictive Utility Diagnostics}
\label{app:frozen-utility-diagnostics}
Table~\ref{tab:utility-validity} reports null calibration, pairing controls, and stability checks on Time-MMD. Rejection rates against falsified contexts use the 95th percentile of the block null; null calibration uses the one-sided threshold $z>1.96$ against the shuffled-past null. Overlapping forecast windows can inflate alternate-window split-half reliability. The time-block split provides a stricter check. In Figure~\ref{fig:utility-validation}(a), standardized exceedance is $e=(\mathrm{raw}-q_{0.95}^{\mathrm{block}})/\mathrm{sd}_{\mathrm{block}}$, where $\mathrm{raw}$ is the observed statistic and the quantile and standard deviation are computed under the block null.

\begin{table*}[t]
\centering
\footnotesize
\setlength{\tabcolsep}{3pt}
\begin{tabular}{@{}>{\raggedright\arraybackslash}p{0.24\linewidth}>{\raggedright\arraybackslash}p{0.40\linewidth}>{\raggedright\arraybackslash}p{0.26\linewidth}@{}}
\toprule
Property & Measurement & Result \\
\midrule
Null calibration & False-positive rate ($z>1.96$) when one causal shuffled-past null draw is scored against the other 19 & 0.072 (one-sided; 0.025 expected) \\
Above-null signal & Share of (population $\times$ horizon) units with $z>1.96$ / $z>0$; share of populations with $u>0$ & 0.418 / 0.703 of 306 units; 25 of 37 populations (0.676) \\
Correct vs falsified context & Block-null rejection rate of incremental utility (given series statistics): correct vs shuffled-past / cross-domain / block-permuted / cyclic / stale context & 0.318 vs 0.047 / 0.047 / 0.036 / 0.063 / 0.182 (192 supported units) \\
Standalone vs incremental & Same rejection rate for standalone utility (no series conditioning): correct vs shuffled-past & 0.672 vs 0.661 \\
Split-half reliability & Spearman between utilities estimated on alternate-window halves (units / populations) & 0.747 / 0.867 \\
Split-half reliability (block split) & Time-block split-half Spearman: correct vs shuffled-past context & 0.251 [p10 0.133; p90 0.337] vs $-0.163$ \\
Bootstrap rank stability & Spearman of bootstrap re-estimates vs full estimate: correct vs shuffled-past & 0.667 [0.474; 0.803] vs 0.436 \\
Top / bottom group overlap & Bootstrap tercile overlap with the full-sample tercile (chance 0.33) & top 0.70; bottom 0.64 \\
Heterogeneity & Population utility quantiles (min / 25\% / median / 75\% / max) over 37 measured populations & $-0.033$ / $-0.002$ / 0.007 / 0.018 / 0.113 (sd 0.027) \\
Association with sample size & Spearman(u; population size n) with a fixed number of facts per window (top-16) & 0.24 (null mean vs n: $-0.77$) \\
Predictor independence & Estimator uses no forecasting model; replacing the series conditioner by a pretrained foundation-model state & Spearman 0.98 with the statistic-conditioned utility \\
\bottomrule
\end{tabular}
\normalsize
\caption{Predictive utility as a property of the data (Time-MMD).}
\label{tab:utility-validity}
\end{table*}

\paragraph{Synthetic validation.}
We generate series whose future target depends on a latent shock that is invisible in the series and is injected into the text representation with strength $\lambda$, while a nuisance text direction is correlated with the series. Using the same estimator, conditioner, and causal shuffled-past null as in the main analysis, estimated utility increases monotonically with $\lambda$ (median per-replicate Spearman 0.96 at $n=240$; Table~\ref{tab:synthetic}). At $\lambda=0$ the share of horizon units whose null-standardized utility exceeds 1.96 is 0.058, above the 0.025 expected for this one-sided threshold (mildly anti-conservative), and this share reaches 0.80 at a true conditional information of 0.036 nats. Under the same threshold, standalone mutual information, which does not condition on the series, exceeds it in 54\% of horizon units at $\lambda=0$ because it credits the series-correlated nuisance direction; this is the failure that the incremental definition is designed to avoid.

\paragraph{Sensitivity.}
Utility rankings over the 37 historical populations are essentially unchanged by the number of null draws (Spearman $\geq 0.99$ for 5 to 100 draws) and moderately stable to the dimension of the series conditioner (0.79 and 0.83 for two and seven statistics). They depend on the number of retained text components (0.93, 0.54, and 0.21 for one, four, and eight components) and degrade for populations below about 120 windows (0.62 at 60). We use two components throughout; in the synthetic study, information outside the retained components is not credited, so predictive information outside the retained components may be missed.

\begin{table*}[t]
\centering
\footnotesize
\begin{tabular}{lrrrrrrr}
\toprule
Injection strength $\lambda$ & 0 & 0.05 & 0.1 & 0.2 & 0.3 & 0.5 & 0.7 \\
\midrule
True conditional information (nats) & 0 & 0.0003 & 0.0014 & 0.0055 & 0.0124 & 0.0355 & 0.0730 \\
Estimated utility $u_P$ & $-0.0004$ & $-0.0002$ & 0.0002 & 0.0032 & 0.0108 & 0.0260 & 0.0652 \\
Rejection, incremental & 0.06 & 0.07 & 0.10 & 0.23 & 0.54 & 0.80 & 0.95 \\
Rejection, standalone & 0.54 & 0.48 & 0.56 & 0.54 & 0.66 & 0.84 & 0.95 \\
\bottomrule
\end{tabular}
\normalsize
\caption{Synthetic validation of the utility estimator ($n=240$ windows per population, 20 replicates). Rejection is the share of horizon units with null-standardized utility above 1.96 (one-sided; 0.025 expected under the null).}
\label{tab:synthetic}
\end{table*}

\section{Implementation Details}
\label{app:implementation}

\paragraph{Numerical forecast.}
We combine the five-seed averaged predictions of six series-only forecasters: DLinear, PatchTST, iTransformer, Transformer, TimeMixer, and LSTM. Denote the six-vector of weights by $w$ and the unit simplex by $\mathcal S=\{w\geq 0:\mathbf 1^\top w=1\}$. Let $L_d(w)$ be the variance-normalized development MSE of the weighted forecast in domain $d$. The global weights $w_G$ minimize the equal-domain mean of $L_d(w)$ over $\mathcal S$. Each domain then uses
\[
w_d=\arg\min_{w\in\mathcal S}
\left[L_d(w)+\gamma\lVert w-w_G\rVert_2^2\right].
\]
Selection over the chronological pre-test slices yields $\gamma=0.1$.
We then refit the ensemble weights using all pre-test slices before test evaluation.

\paragraph{Predictive utility.}
We group historical windows by domain and chronological block, keeping only windows whose outcomes were observed by the measurement cutoff. Test forecasts use pre-test populations. The series conditioner $Z_X$ consists of the last value, mean, standard deviation, and ordinary least-squares slope of the normalized lookback window. For the utility estimator, we consider up to the 64 most recent facts eligible at the forecast origin and retain up to 16 according to the fact-ranking rule. We mean-pool their frozen \texttt{e5-base-v2} embeddings and reduce the pooled representation to two principal components within each historical reference population.

We estimate conditional mutual information from the joint covariance after mapping marginal ranks to standard normal quantiles \citep{ince2017statistical}. For population $P$ and horizon step $h$, let $\hat I_{\mathrm{obs},h}$ be the estimate under observed pairing, and let $\hat I_{\mathrm{null},h,b}$ be the estimate using donor draw $b$. The null uses 20 causal shuffled-past donor draws from the same domain. We compute
\[
\begin{aligned}
u_P&=\operatorname{mean}_h
  [\hat I_{\mathrm{obs},h}-\operatorname{mean}_b\hat I_{\mathrm{null},h,b}],\\
\sigma_P&=\operatorname{mean}_h\operatorname{sd}_b
  (\hat I_{\mathrm{null},h,b}),\\
q_P&=\Phi(u_P/\sigma_P).
\end{aligned}
\]
This implements the null correction in Equation~\eqref{eq:cop-targets} horizon by horizon. Populations with fewer than 60 supported observations and unsupported domains such as SocialGood receive the neutral score $q_P=0.5$. No zero-null-variance case occurred.


\paragraph{Text correction module.}
For the same forecast origin and horizon, we compute
\[
\Delta_{\mathrm{text},q}=
  \hat Y_{\mathrm{mm},q}-\hat Y_{\mathrm{ts},q},
\]
where $\hat Y_{\mathrm{mm},q}$ and $\hat Y_{\mathrm{ts},q}$ are the matched text-augmented and series-only PatchTST forecasts. The text-augmented PatchTST uses frozen \texttt{e5-base-v2} representations reduced to eight principal components per domain. Its PatchTST backbone and residual head train jointly.

\paragraph{Forecast-time routing features.}
The 15 components of $z_q$ are grouped below. We normalize each component using its training median and interquartile range, then clip it to $[-5,5]$.

\begin{itemize}
\item \textbf{Forecast dispersion.} Dispersion of the numerical ensemble, series-only PatchTST, and text-augmented PatchTST.
\item \textbf{Correction magnitude.} Absolute, early-horizon, late-horizon, and relative correction magnitudes.
\item \textbf{Forecast disagreement.} Disagreement between the numerical forecast and the series-only PatchTST forecast.
\item \textbf{Forecast setup.} Normalized horizon and weekly-frequency indicator.
\item \textbf{Context metadata.} Fact count, mean, minimum, and maximum fact age, and a text-present indicator.
\end{itemize}

\paragraph{Utility-informed gate.}
The experimental gate is parameterized as
\[
g_q=\operatorname{sigmoid}\!\left(
\frac{h_\theta(z_q)+\alpha \beta^\top\phi(q_P)+c}{T}
\right),
\]
where $h_\theta$ maps the routing features to a scalar, $\beta$ weights the utility basis, $\alpha$ scales the utility term, $c$ is a bias, and $T$ is the gate temperature. 
The basis \(\phi(q)\) contains \(q\), \(q^2\), and radial basis functions centered at \(0.2\), \(0.5\), and \(0.8\).

Table~\ref{tab:impl-settings} summarizes the module settings. The neutral utility score remains an input to the gate together with $z_q$.

\paragraph{Gate training protocol.}
Hyperparameters are selected by forward-chaining validation over six chronological pre-test slices (fold4, fold3, fold2, fold1, fold0, val). 
For each validation slice from fold3 through val, the gate is fitted, within each domain, on preceding slices and evaluated on the next slice. 
The selected configuration is then refit on all six pre-test slices.

We optimize the gate with full-batch AdamW for 300 steps using learning rate \(5.763\times10^{-4}\) and weight decay \(4.539\times10^{-3}\). 
The selected sparsity weight is
$\lambda_{\mathrm{sp}}=1.194\times10^{-3}$.
The correction scale \(s\) is searched jointly with the other gate hyperparameters over \(s\in[0,2]\); the selected value is \(s=1.746\) and is held fixed during the final refit.

\begin{table}[t]
\centering
\footnotesize
\setlength{\tabcolsep}{3pt}
\begin{tabular}{@{}>{\raggedright\arraybackslash}p{0.37\columnwidth}>{\raggedright\arraybackslash}p{0.58\columnwidth}@{}}
\toprule
Component & Setting \\
\midrule
Numerical weights & Simplex, domain shrinkage $\gamma=0.1$ \\
Utility estimator & Two text PCs, 20 shuffled-past null draws, 60-observation minimum \\
Text correction & Eight text PCs, two-layer MLP, width 64, ReLU, dropout 0.1 \\
Routing MLP $h_\theta$ & Two layers, width 16, GELU \\
Correction scale & $s=1.746$ \\
\bottomrule
\end{tabular}
\normalsize
\caption{Time-MMD implementation settings.}
\label{tab:impl-settings}
\end{table}

\paragraph{Evaluation and uncertainty.}
We average predictions across seeds 911--915 before scoring. For each domain $d$, we divide MSE by $\operatorname{Var}(Y_d)$ and MAE by $\operatorname{sd}(Y_d)$, computed from its test targets. Reported means weight domains equally. For paired comparisons, we resample the same forecast-origin blocks for both methods within each domain. A block spans as many origins as the forecast horizon. For each of 2,000 draws (bootstrap seed 11), we compute the domain-wise paired differences and average them with equal weights.

\paragraph{Computational cost.}
All UTIF-specific stages run on CPU (Table~\ref{tab:cost}); graphics hardware is needed only to train the numerical and text-augmented forecasters, which UTIF takes as given. Utility estimation is a one-off offline cost, and the admission gate adds microseconds per forecast window.

\begin{table*}[t]
\centering
\footnotesize
\begin{tabular}{lll}
\toprule
Stage & Resources & Cost \\
\midrule
Utility estimation (37 populations, 20 null draws) & 8 CPU processes & 95 s (one-off) \\
Gate configuration search, Table~\ref{tab:timemmd-main} / Table~\ref{tab:matched-ablation} & 1024 / 512 configurations & $\approx$30 / $\approx$17 CPU core-hours \\
\quad per configuration (5 forward-chaining fits) & 1 CPU thread & $\approx$2 CPU core-minutes \\
Gate inference & 1 CPU thread & $\approx$3\,$\mu$s per window \\
Peak memory & & $<$1 GB \\
\bottomrule
\end{tabular}
\normalsize
\caption{Computational cost of the UTIF-specific stages on Time-MMD (CPU only).}
\label{tab:cost}
\end{table*}

\counterwithin{figure}{section}
\section{Predictive-Utility Validation on FNSPID}
\label{app:fnspid}

\paragraph{Monthly measurement.}
FNSPID \citep{fnspid} provides a second text--time-series setting for measuring predictive utility. Each reference population pools text-present training observations across all entities in a calendar month. The 48 months from January 2016 through December 2019 contain 1,793,203 observations. Monthly counts range from 23,724 to 49,512, with a median of 37,649. For each month we compute the utility contrast $U_{\Delta}$ by subtracting the mean conditional mutual information (CMI) across 99 same-date wrong-entity Sattolo derangements from the CMI under the correct pairing.

\begin{figure}[t]
  \centering
  \includegraphics[width=\columnwidth]{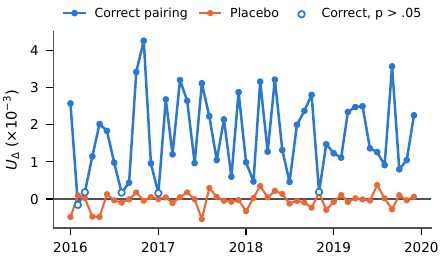}
  \caption{Monthly predictive-utility validation on FNSPID. Null-corrected utility is positive in 47 of 48 months under correct text--target pairing. Matched wrong-entity placebo measurements stay centered near zero. Hollow markers denote correct-pairing months with $p>0.05$.}
  \label{fig:fnspid-monthly-utility}
\end{figure}

Figure~\ref{fig:fnspid-monthly-utility} shows that monthly utility stays positive in 47 of the 48 months under correct pairing. The monthly rejection counts are 43 for the correct pairing and zero for the matched placebo.

\begin{table}[t]
\centering
\footnotesize
\setlength{\tabcolsep}{3pt}
\begin{tabular}{@{}>{\raggedright\arraybackslash}p{0.45\columnwidth}>{\raggedright\arraybackslash}p{0.50\columnwidth}@{}}
\toprule
Measurement & FNSPID result \\
\midrule
Correct monthly rejection & 43/48 (89.6\%) \\
Placebo monthly rejection & 0/48 (0.0\%) \\
Months with $U_{\Delta}>0$ & 47/48 (sign-test $p=3.5\times10^{-13}$) \\
Mean utility, correct & $0.001693$ $[0.001430,\,0.001946]$ \\
Mean utility, placebo & $-0.000027$ $[-0.000073,\,0.000025]$ \\
Shuffled-text rejection & 192/4,752 (4.0\%) \\
Permuted-target rejection & 12/240 (5.0\%) \\
Split-half Spearman, correct & $0.672$ $[0.551,\,0.753]$ \\
Split-half Spearman, placebo & $0.016$ $[-0.061,\,0.086]$ \\
Adjusted split-half Spearman, correct and placebo & $0.648$ $[0.510,\,0.739]$ vs.\ $0.021$ \\
Spearman with mean text count & $-0.136$ \\
\bottomrule
\end{tabular}
\normalsize
\caption{Validation of monthly predictive utility on FNSPID.}
\label{tab:fnspid-utility}
\end{table}

\paragraph{Pairing and reliability.}
Table~\ref{tab:fnspid-utility} uses a common month-level significance criterion of $p\leq 0.05$ under the 99-null construction. For the shuffled-text control, each frozen null assignment is treated as the candidate pairing and scored against the remaining assignments. For the target-permutation control, five within-date target permutations are evaluated per month. The rejection rates distinguish correct pairing from both falsifications. Split-half reliability compares monthly estimates from non-overlapping entity halves over 20 repeated splits. Brackets in the table give month-block bootstrap 95\% confidence intervals. Nuisance adjustment preserves this monthly reliability, and the association with mean text count is weak.

\end{document}